\documentclass[10pt,twocolumn,letterpaper]{article}

\usepackage[pagenumbers]{cvpr} 

\definecolor{cvprblue}{rgb}{0.21,0.49,0.74}
\usepackage[pagebackref,breaklinks,colorlinks,allcolors=cvprblue]{hyperref}

\def\confName{CVPR}
\def\confYear{2027}

\usepackage{subcaption}
\usepackage{multirow}
\usepackage{graphicx}
\usepackage{booktabs}
\usepackage{colortbl}
\usepackage{algorithm}
\usepackage{algpseudocode}
\newcommand{\best}[1]{\textcolor{red}{\textbf{#1}}}
\newcommand{\sbest}[1]{\textcolor{blue}{\textbf{#1}}}

\title{SampleVGGT: Breaking the Eviction Bias for Accurate and Efficient Long-Horizon Visual Geometry Streaming}

\author{
Tho Mai \qquad Yi Chen \qquad Gyeongrok Yang \qquad Adiwena Putra \qquad Joo-Young Kim\\
Korea Advanced Institute of Science and Technology\\
{\tt\small \{thomh1511, chenyi, toddlerf, adiwena.research, jooyoung1203\}@kaist.ac.kr}
}

\begin{document}
\maketitle
\begin{abstract}
Reconstructing 3D geometry from streaming video requires accurate predictions and efficient processing over long sequences. 
Recent advances, such as StreamVGGT, enable high-quality online 3D geometry prediction through causal attention and key-value (KV) caching, but its continuously growing cache increases memory consumption and computation, limiting long-horizon scalability.
Recent methods therefore employ importance-based eviction, assuming that retaining high-scoring tokens preserves the most useful geometric information.
In this work, we argue that this assumption introduces selection bias by repeatedly favoring certain visual regions over others, reducing geometric diversity, while importance scoring and ranking impose additional computational overhead.
To address these limitations, we propose SampleVGGT, a training-free framework that combines score-independent, unbiased token sampling with temporally balanced retention to preserve diverse geometric information under a fixed KV cache budget.
We further introduce Prospective Anchor Registration that leverages temporal continuity to preserve complementary geometric references without retroactive KV cache updates.
Extensive evaluations demonstrate state-of-the-art performance under bounded memory consumption. Compared to the strongest baselines, SampleVGGT reduces reconstruction accuracy error by up to 38\% and camera trajectory error by 24\%, while supporting ultra-long sequences and having lower latency and memory usage, demonstrating its effectiveness for long-horizon 3D geometry streaming.
\end{abstract}    
\section{Introduction}
\label{sec:intro}

Recovering 3D geometry from continuous visual observations is a fundamental task in computer vision, with applications in autonomous driving, augmented reality, and embodied intelligence.
Unlike reconstruction from fixed image collections, streaming 3D reconstruction requires continuously updating scene geometry as new frames arrive.
This task is challenging because estimating 3D structures from 2D observations involves inherent depth and scale ambiguities, requiring multiple viewpoints to establish consistent geometry.
Moreover, practical applications demand accurate geometric predictions, efficient processing, and long-term consistency across extended video sequences.

Traditional 3D reconstruction encompasses several established computer vision problems, including Structure-from-Motion (SfM) \cite{SfM_ECCV24_Liu, SfM_ECCV24_Pan}, Multi-View Stereo (MVS) \cite{MVS_ECCV18_Yao, MVS_CVPR19_Yao, MVS_CVPR20_Gu}, and Simultaneous Localization and Mapping (SLAM) \cite{ORBSLAM, ORBSLAM2, ORBSLAM3}.
Recent advances in geometric foundation models enable end-to-end 3D prediction, with Visual Geometry Grounded Transformer (VGGT) \cite{VGGT} estimating camera poses, depth maps, and 3D point maps.
However, VGGT processes a fixed set of images jointly and does not natively support incremental inference as new frames arrive.

To support continuous inference, streaming approaches maintain historical information through explicit spatial memory (Spann3R \cite{Spann3R} and Point3R \cite{Point3R}), or compact recurrent representations (CUT3R \cite{CUT3R} and TTT3R \cite{TTT3R}).
A notable development in this direction is StreamVGGT\cite{StreamVGGT}, which adapts VGGT for online inference through temporal causal attention and key-value (KV) caching, enabling incremental processing without recomputing historical representations.
Nevertheless, its continuously growing KV cache increases memory consumption and attention computation, eventually preventing long-duration streaming.

To mitigate this issue, existing methods \cite{InfiniteVGGT,incvggt,OVGGT} exploit the assumption that historical representations contain redundancy, allowing non-critical tokens to be discarded.
Specifically, these methods estimate token importance and retain only the highest-scoring historical tokens.
However, score-based strategies introduce two key limitations for 3D geometry prediction.
First, unlike language and vision-language models that often rely on explicit semantic queries, dense geometric prediction requires broad spatial coverage across scenes.
Meanwhile, importance-based selection may repeatedly favor certain regions while discarding other geometric information, resulting in biased historical representations.
Second, importance estimation and high-scoring token selection introduce additional computational overhead, reducing inference efficiency.

To address these limitations, we propose \textbf{SampleVGGT}, an efficient, training-free framework for long-horizon 3D geometry streaming through \textbf{sampling-based KV cache eviction}.
By adopting score-independent token selection, SampleVGGT avoids systematically favoring particular visual regions while eliminating importance scoring and ranking overhead.
However, naive sampling implementations such as random eviction create a temporal imbalance toward recent observations due to repeated eviction rounds, while stride-based sampling introduces spatial selection bias through its deterministic selection pattern.
SampleVGGT addresses these challenges by combining unbiased token sampling with temporal balancing to maintain diverse geometric observations across frames. 
We further introduce dynamic anchor management to preserve complete geometric references as the scene evolves without requiring retroactive KV cache updates. 
Together, these mechanisms enable accurate and efficient long-horizon inference under a fixed KV cache budget.

Our main contributions are summarized as follows:

1. We identify the \textbf{eviction bias and computational overhead} of existing KV cache eviction frameworks in dense 3D geometry prediction. 

2. We propose \textbf{SampleVGGT,} a score-independent, temporally balanced eviction strategy, to achieve an unbiased and balanced representation of historical observations.

3. We introduce \textbf{Prospective Anchor Registration (PAR)}, leveraging temporal continuity to retain complete geometric references without retroactive KV cache updates.

4. We demonstrate state-of-the-art accuracy and efficiency across multiple 3D geometry tasks, including ultra-long sequences, under bounded memory consumption.

\section{Related Work}
\label{sec:related_work}

\subsection{Traditional 3D Reconstruction}

\begin{figure*}[t]
    \centering
    \begin{subfigure}[b]{0.245\textwidth}
        \centering
        \includegraphics[width=\linewidth]{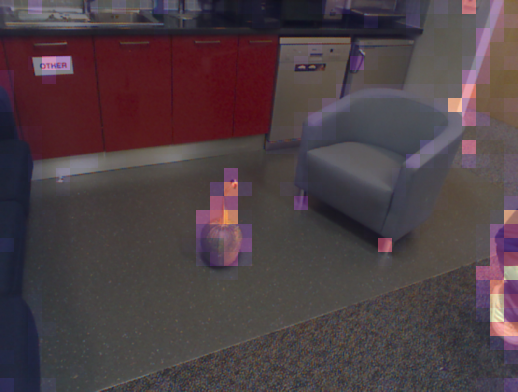}
        \caption{Frame 2 (with attention map)}
        \label{fig:a}
    \end{subfigure}
    \hfill
    \begin{subfigure}[b]{0.245\textwidth}
        \centering
        \includegraphics[width=\linewidth]{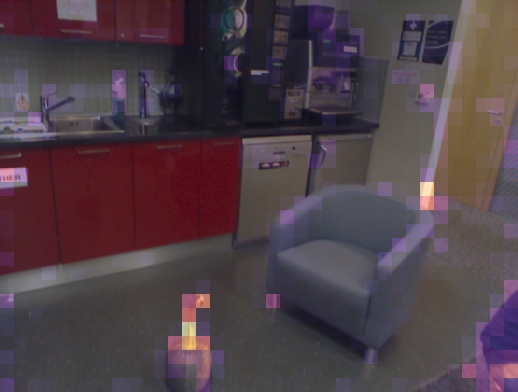}
        \caption{Frame 46 (with attention map)}
        \label{fig:b}
    \end{subfigure}
    \hfill
    \begin{subfigure}[b]{0.245\textwidth}
        \centering
        \includegraphics[width=\linewidth]{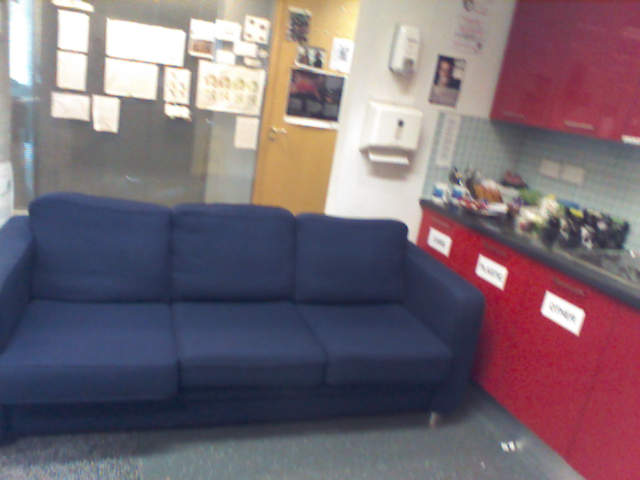}
        \caption{Frame 400}
        \label{fig:c}
    \end{subfigure}
    \hfill
    \begin{subfigure}[b]{0.245\textwidth}
        \centering
        \includegraphics[width=\linewidth]{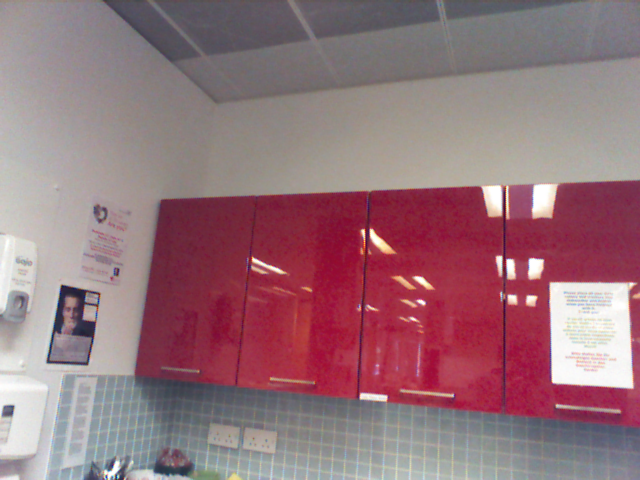}
        \caption{Frame 999}
        \label{fig:d}
    \end{subfigure}

    \caption{\textbf{Visualization Results.} \textbf{(a-b)} Attention maps (Layer 1) repeatedly emphasize the same objects across different frames, despite changes in viewpoint. \textbf{(c-d)} Over time, older frames and new frames share little context in common.}
    \label{fig:attn_visual}
\end{figure*}

Classical 3D reconstruction research has largely centered on Structure-from-Motion (SfM) \cite{SfM_ECCV24_Liu, SfM_ECCV24_Pan}, Simultaneous Localization and Mapping (SLAM) \cite{ORBSLAM, ORBSLAM2, ORBSLAM3}, and Multi-View Stereo (MVS) \cite{MVS_ECCV18_Yao, MVS_CVPR19_Yao, MVS_CVPR20_Gu}.
SfM recovers camera poses and sparse scene geometry from unordered image collections through feature extraction \cite{featureextract_CVPR18, featureextract_CVPR19}, feature matching \cite{pairmatch_CVPR20, pairmatch_CVPR21, pairmatch_ICCV21, pairmatch_CVPR22, pairmatch_ICCV23}, triangulation, and bundle adjustment \cite{bundle}.
While SfM typically operates offline, SLAM focuses on real-time camera tracking and scene mapping from sequential observations.
Feature-based SLAM systems maintain spatial landmarks and improve trajectory consistency through loop closure and pose optimization, but often produce sparse or semi-dense reconstructions.
In contrast, MVS aims to recover dense scene geometry from multiple images with known camera poses.

Despite their effectiveness, these methods often involve complex multiple processing stages and expensive geometric optimization, while errors in intermediate stages may propagate and reduce robustness. To improve their efficiency and robustness, subsequent studies incorporated deep learning into individual components, particularly feature extraction and matching, paving the way for end-to-end reconstruction frameworks.

\subsection{Geometric Foundation Models}

The emergence of Transformer-based geometric models has introduced a new approach to 3D understanding through direct geometric prediction. DUSt3R \cite{DUSt3R} pioneered this direction by estimating dense 3D point maps from unposed image pairs, bypassing conventional feature matching and geometric optimization during pairwise inference. MonST3R \cite{MonST3R} further extends this formulation to handle dynamic scenes. However, their pairwise architectures require additional global alignment when reconstructing scenes from multiple views.

To support multi-view inference within a unified framework, Fast3R \cite{Fast3R} introduces parallel information exchange across multiple input images, while VGGT \cite{VGGT} achieves remarkable geometric prediction performance through a large-scale Transformer with alternating frame-wise and global attention to jointly predict camera poses, depth maps, and 3D point maps. 
Although global attention enables information exchange across multiple views, its quadratic computational complexity introduces substantial latency and memory overhead as the number of input frames increases.
Nevertheless, VGGT's success has encouraged further research to improve the accuracy and scalability of geometric foundation models. 
Notable examples include eVGGT \cite{eVGGT}, which reduces model complexity through knowledge distillation, FastVGGT \cite{FastVGGT}, which accelerates inference through token reduction, and VGGTLong \cite{VGGTLong}, which extends reconstruction to longer sequences through submap-based processing.
Nevertheless, these approaches largely rely on offline inference, where input images are processed jointly rather than continuously.

\subsection{Streaming 3D Reconstruction}

To enable online geometric prediction, recent studies explored architectures that progressively process incoming frames while maintaining historical context. 
Spann3R \cite{Spann3R} and Point3R \cite{Point3R} incorporate explicit spatial memory to support information exchange across sequential observations. 
Although these approaches preserve historical geometric information, their memory requirements increase as new observations are incorporated.
Another direction employs recurrent representations, as demonstrated by CUT3R \cite{CUT3R}, TTT3R \cite{TTT3R}, TTSA3R \cite{TTSA3R}, and MUT3R \cite{MUT3R}, which encode previous observations into compact states. 
While they reduce the need to retain complete historical features, limited memory capacity can result in information loss and reduced geometric consistency over extended sequences.

Alternatively, causal-attention-based methods, 
such as StreamVGGT \cite{StreamVGGT},
enable incremental inference by caching KV representations from previously processed frames. 
In particular, StreamVGGT adapts  VGGT architecture to streaming inputs through temporal causal attention, avoiding repeated computation over historical frames. 
However, retaining all historical KV states introduces memory and attention computation costs that increase with sequence length. 
Consequently, StreamVGGT faces scalability challenges during long-term inference, motivating more efficient management of historical geometric information.

Recent methods further address the growing memory of causal-attention-based models through selective KV cache management. InfiniteVGGT \cite{InfiniteVGGT}, IncVGGT \cite{incvggt}, and OVGGT \cite{OVGGT} estimate token importance to rank and evict less important historical tokens, maintaining a bounded KV cache. 
RetrieveVGGT \cite{RetrieveVGGT} instead retrieves relevant historical frames from stored observations. However, despite recognizing the importance of diversity, these score-based strategies may still systematically favor particular visual regions in their token selection process while introducing additional computational overhead from scoring and sorting. 

\section{Methodology}
\label{method}

SampleVGGT is a training-free framework built upon StreamVGGT \cite{StreamVGGT} for long-horizon 3D geometry streaming under a fixed KV cache budget.
It combines score-independent token sampling with temporally balanced retention to avoid selection bias and maintain balanced representations across frames.
Additionally, Prospective Anchor Registration (PAR) preserves complete geometric references as scenes evolve without retroactive cache updates.

\subsection{Preliminaries and Limitations}
\label{3_1}
Built on VGGT \cite{VGGT}, StreamVGGT \cite{StreamVGGT} enables incremental 3D geometry prediction through causal attention and KV caching, allowing incoming frames to reuse historical representations. However, retaining all historical KV tokens increases memory consumption and attention computation, motivating selective eviction under a fixed cache budget.

Attention-based KV cache eviction has demonstrated promising results in large language models (LLMs) and vision-language models (VLMs), where token importance can be determined based on their relevance to specific tasks or prompts \cite{LaProx, sparsevlm}. 
In particular, LLMs aggregate contextual information through attention to predict a single output token at each autoregressive decoding step, while VLMs often prioritize specific visual regions relevant to the input query.
In contrast, dense 3D geometry prediction produces spatially distributed outputs, such as depth and point maps. Different spatial locations may rely on different historical observations, making it important to consider geometric coverage beyond some specific regions.
As Fig.~\ref{fig:attn_visual} illustrates, certain objects (such as pumpkin, nameplate, and chair leg) consistently receive high attention scores across frames, even as positions change. 
Consequently, attention-based eviction repeatedly prioritizes tokens associated with the same objects across multiple frames, causing their representations to dominate the KV cache while other regions' information is aggressively discarded. 
This systematic selection bias results in an imbalanced environmental representation and can degrade geometric prediction accuracy.

Furthermore, score-based eviction methods introduce additional computational overhead. 
For example, although OVGGT \cite{OVGGT} leverages existing information in feed-forward network (FFN) residual magnitudes, it still incurs additional score-processing overhead and requires output-to-KV-cache feedback for update.
The overhead becomes more significant for methods relying on attention weights \cite{incvggt}, as their scoring mechanisms are incompatible with FlashAttention's optimized execution, which avoids materializing attention matrices, necessitating additional heavy computation to extract these scores.
Moreover, beyond the importance-scoring overhead, these approaches typically require computationally expensive ranking operations, such as top-$k$ selection, over large candidate pools, introducing additional latency and reducing inference efficiency.

\begin{figure*}[t]
    \centering
    \includegraphics[width=\textwidth]{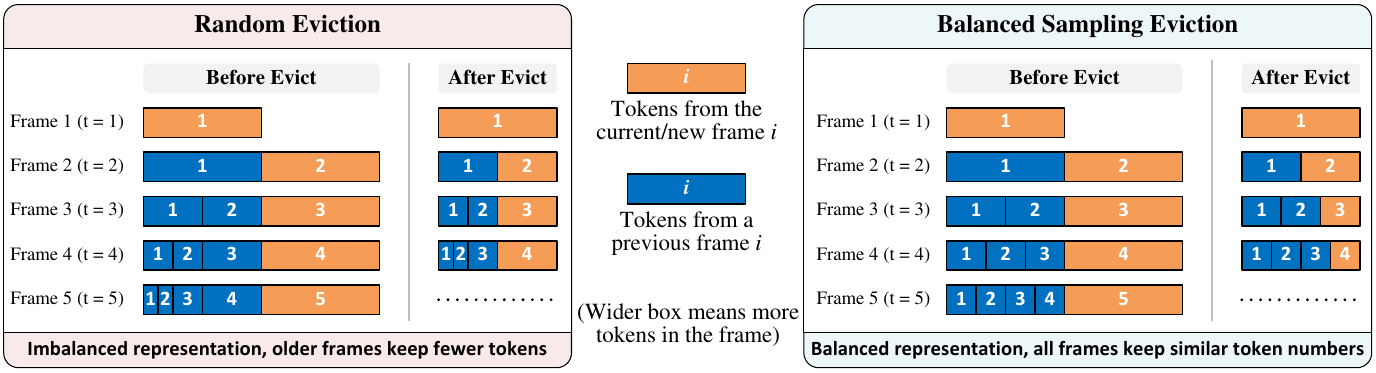}
    \caption{\textbf{(Left)} Naive randomization applies the same retention rate to all tokens, causing older frames to lose more tokens after repeated eviction. \textbf{(Right)} Separate retention rates for historical and incoming tokens maintain a balanced representation across frames. Anchor frames are excluded for simplicity, and the width of each colored block is proportional to the number of tokens in the corresponding frame.}
    \label{fig:blancing}
\end{figure*}

\subsection{Sampling-Based Eviction}
\label{3_2}

Random eviction offers a simple alternative to score-based KV cache eviction by eliminating token importance estimation and ranking.
Unlike score-based selection, which may repeatedly favor the same regions, random sampling avoids such systematic preferences.
Furthermore, overlapping observations across nearby frames \cite{hevc} allow independently sampled tokens to provide complementary geometric information.
However, \textbf{naive randomization introduces a temporal imbalance.} Since older frames have undergone more eviction rounds, their retained tokens progressively decrease, causing the cache to favor recent frames.
To address this issue, we propose a balanced sampling strategy that applies separate retention rates to historical and newly added tokens, as illustrated in Fig.~\ref{fig:blancing}.

\textbf{Our framework distinguishes three types of frames:} protected anchor frames, historical frames, and the incoming frame. Anchor frames, discussed in Section \ref{3_3}, are excluded from eviction and omitted from Fig.~\ref{fig:blancing} for clarity.

Let $F$ denote the total number of processed frames, $P$ the number of tokens per frame, and $B$ the total KV-cache budget.
We define $\mathcal{A}_F$ as the set of currently protected anchor frames, whose size $A$ satisfies
\begin{equation}
A=|\mathcal{A}_F|,\qquad A\leq A_{\max},
\end{equation}
where $A_{\max}$ is the maximum number of protected anchors. Unlike $A_{\max}$, $A$ dynamically changes as anchors are selected or demoted. The number of evictable frames and their available budget are therefore
\begin{equation}
T=F-A,\qquad b=B-AP.
\end{equation}

For a non-anchor incoming frame, let $N_{\mathrm{old}}$ denote the total number of historical tokens, while the incoming frame contributes $P$ new tokens. The average number of retained tokens per historical frame and the target number of tokens per evictable frame are
\begin{equation}
\mu = \frac{N_{\mathrm{old}}}{F-A-1},
\quad
\tau = \frac{B-AP}{F-A}.
\end{equation}

Based on these targets, we calculate separate retention rates for historical and incoming tokens
\begin{equation}
r_{\mathrm{old}} = \min\left(\frac{\tau}{\mu},1\right),
\quad
r_{\mathrm{new}} = \min\left(\frac{\tau}{P},1\right).
\end{equation}

Since historical frames generally contain fewer tokens ($\mu<P$), a higher retention rate is assigned to historical tokens to compensate for previous eviction rounds.

Finally, the number of tokens retained from each region is determined by
\begin{equation}
\begin{aligned}
\hat n_{\mathrm{old}} &=
\operatorname{round}(r_{\mathrm{old}}N_{\mathrm{old}}),\\
n_{\mathrm{old}} &=
\operatorname{clip}(\hat n_{\mathrm{old}},L,U),\\
n_{\mathrm{new}} &= b-n_{\mathrm{old}},
\end{aligned}
\end{equation}
where $L=\max(0,b-P)$ and $U=\min(b,N_{\mathrm{old}})$ ensure that the total retained tokens satisfy the available budget. Tokens are then uniformly sampled without replacement from each region. When the incoming frame is selected as an anchor, its tokens are protected, and sampling is applied only to the remaining historical tokens.

\textbf{This strategy maintains balanced historical information} in expectation while avoiding score-dependent selection and its associated computational overhead.
\subsection{Prospective Anchor Registration (PAR)}
\label{3_3}

\begin{table*}[t]
\centering
\caption{Performance comparison on 7-Scenes and NRGBD datasets. The \best{best} and \sbest{second best} results are highlighted.}
\label{tab:mv_recon}
\resizebox{\textwidth}{!}{
\begin{tabular}{l cccccc c cccccc} 
\toprule
\multirow{3}{*}{Method} & \multicolumn{6}{c}{7-Scenes} & & \multicolumn{6}{c}{NRGBD} \\
\cmidrule(lr){2-7} \cmidrule(lr){9-14}
& \multicolumn{2}{c}{Acc $\downarrow$} & \multicolumn{2}{c}{Comp $\downarrow$} & \multicolumn{2}{c}{NC $\uparrow$} & & \multicolumn{2}{c}{Acc $\downarrow$} & \multicolumn{2}{c}{Comp $\downarrow$} & \multicolumn{2}{c}{NC $\uparrow$} \\
\cmidrule(lr){2-3} \cmidrule(lr){4-5} \cmidrule(lr){6-7} \cmidrule(lr){9-10} \cmidrule(lr){11-12} \cmidrule(lr){13-14}
& Mean & Med. & Mean & Med. & Mean & Med. & & Mean & Med. & Mean & Med. & Mean & Med. \\
\midrule
Spann3R \cite{Spann3R} & 0.106 & 0.072 & 0.051 & 0.028 & 0.538 & 0.557 & & 0.237 & 0.120 & 0.092 & 0.026 & 0.576 & 0.616 \\
CUT3R \cite{CUT3R} & 0.162 & 0.118 & 0.092 & 0.032 & 0.533 & 0.548 & & 0.425 & 0.325 & 0.172 & 0.056 & 0.530 & 0.539 \\
Point3R \cite{Point3R} & 0.072 & 0.034 & 0.027 & 0.013 & 0.552 & 0.578 & & 0.244 & 0.138 & 0.046 & \sbest{0.006} & 0.569 & 0.605 \\
StreamVGGT \cite{StreamVGGT} & \multicolumn{6}{c}{\cellcolor{gray!10}\textit{\textcolor{gray}{OOM}}} & & \multicolumn{6}{c}{\cellcolor{gray!10}\textit{\textcolor{gray}{OOM}}} \\
InfiniteVGGT \cite{InfiniteVGGT} & 0.044 & 0.018 & 0.025 & \sbest{0.005} & 0.562 & 0.594 & & 0.079 & 0.054 & 0.038 & 0.008 & 0.643 & 0.748 \\
IncVGGT \cite{incvggt} & 0.047 & 0.017 & 0.025 & \sbest{0.005} & 0.559 & 0.588 & & 0.087 & 0.054 & 0.034 & \sbest{0.006} & 0.632 & 0.726 \\
RetrieveVGGT \cite{RetrieveVGGT} & 0.035 & 0.015 & \best{0.019} & \best{0.004} & \sbest{0.563} & \sbest{0.595} & & 0.057 & 0.041 & \sbest{0.028} & \sbest{0.006} & \sbest{0.652} & \sbest{0.760} \\
OVGGT \cite{OVGGT} & \sbest{0.024} & \sbest{0.008} & \sbest{0.020} & \best{0.004} & 0.561 & 0.593 & & \sbest{0.053} & \sbest{0.032} & 0.029 & \sbest{0.006} & 0.640 & 0.736 \\
\textbf{SampleVGGT (Ours)} & \best{0.019} & \best{0.006} & \sbest{0.020} & \best{0.004} & \best{0.564} & \best{0.596} & & \best{0.033} & \best{0.019} & \best{0.022} & \best{0.004} & \best{0.671} & \best{0.790} \\
\bottomrule
\end{tabular}
}
\end{table*}

\begin{table}[t]
\centering
\caption{Performance comparison on Bonn and Sintel datasets. The \best{best} and \sbest{second best} results are highlighted.}
\label{tab:video_depth}
\resizebox{\columnwidth}{!}{
\begin{tabular}{l c c c c}
\toprule
\multirow{2}{*}{Method} & \multicolumn{2}{c}{Bonn} & \multicolumn{2}{c}{Sintel} \\
\cmidrule(lr){2-3} \cmidrule(lr){4-5}
& Abs Rel $\downarrow$ & $\delta < 1.25 \uparrow$ & Abs Rel $\downarrow$ & $\delta < 1.25 \uparrow$ \\
\midrule
Spann3R \cite{Spann3R} & 0.103 & 0.919 & 0.577 & 0.374 \\
CUT3R \cite{CUT3R} & 0.101 & 0.921 & 0.429 & 0.466 \\
Point3R \cite{Point3R} & 0.091 & 0.939 & 0.488 & 0.456 \\
InfiniteVGGT \cite{InfiniteVGGT} & 0.084 & 0.949 & 0.326 & 0.654 \\
IncVGGT \cite{incvggt} & 0.087 & 0.948 & 0.330 & 0.646 \\
RetrieveVGGT \cite{RetrieveVGGT} & 0.083 & \sbest{0.950} & \best{0.321} & \sbest{0.655} \\
OVGGT \cite{OVGGT} & \sbest{0.080} & 0.947 & 0.327 & \sbest{0.655} \\
\textbf{SampleVGGT} & \best{0.074} & \best{0.951} & \sbest{0.324} & \best{0.658} \\
\bottomrule
\end{tabular}
} 
\end{table}

Maintaining consistent 3D geometry over long sequences requires reliable historical references. Existing approaches \cite{InfiniteVGGT, OVGGT, lingbot} permanently retain the initial frames as anchors to preserve a consistent coordinate system. However, as the camera moves through different regions, the initial frame may no longer share sufficient geometric information with current observations (as illustrated in Fig.~\ref{fig:attn_visual}), limiting its effectiveness as a reference. 

OVGGT \cite{OVGGT} extends anchor protection beyond the initial frames by selectively preserving high-scoring tokens from subsequent observations; however, doing so introduces selection bias that favors certain geometric regions over others. Furthermore, since token selection decisions rely on predicted geometry, OVGGT requires a feedback step from the model outputs to the KV cache to retroactively protect selected tokens, introducing additional cache management overhead.

To address the limitations of existing approaches, we introduce \textbf{Prospective Anchor Registration (PAR)} to preserve comprehensive geometric information across changing viewpoints with minimal computational overhead.
Rather than selecting individual high-scoring tokens, PAR preserves complete anchor frames that provide sufficient complementary geometric observations, ensuring diverse and unbiased spatial coverage.
Specifically, to identify when a new reference is needed, we estimate geometric overlap between the current observation and the latest anchor by projecting a sampled subset of 3D points into the current camera view.
When the overlap falls below a predefined threshold, the existing anchor is considered to provide insufficient geometric context for the current scene, indicating the need for a new reference. Rather than retroactively updating the KV cache of the current frame, \textbf{we exploit the temporal continuity of streaming video, where consecutive frames typically exhibit only minor changes in viewpoint} \cite{hevc}, and designate the subsequent frame as the new anchor. This allows its KV representations to be protected directly upon insertion, avoiding retroactive cache updates while preserving nearly identical geometric observations.
To ensure bounded memory consumption, we limit the number of protected anchors and demote older anchors to regular historical frames once this limit is reached.

\section{Experiments}
\label{experiments}

\paragraph{Evaluation Scenarios.}
To validate SampleVGGT comprehensively against existing methods, we perform evaluation across three demanding tasks: 3D reconstruction (Sec. \ref{4_1}), video depth estimation (Sec. \ref{4_2}), and camera pose estimation (Sec. \ref{4_3}) that include ultra-long sequences of nearly 8,500 frames, providing a challenging long-horizon benchmark. Additionally, we conduct an efficiency analysis (Sec. \ref{4_5}) to assess scalability across increasing sequence lengths, as well as ablation studies (Sec. \ref{ablation}) to examine the robustness and generalizability of our proposed approach. 
Together, they demonstrate SampleVGGT's superior performance compared to existing methods.

\begin{figure*}[t]
    \centering
    \includegraphics[width=\linewidth]{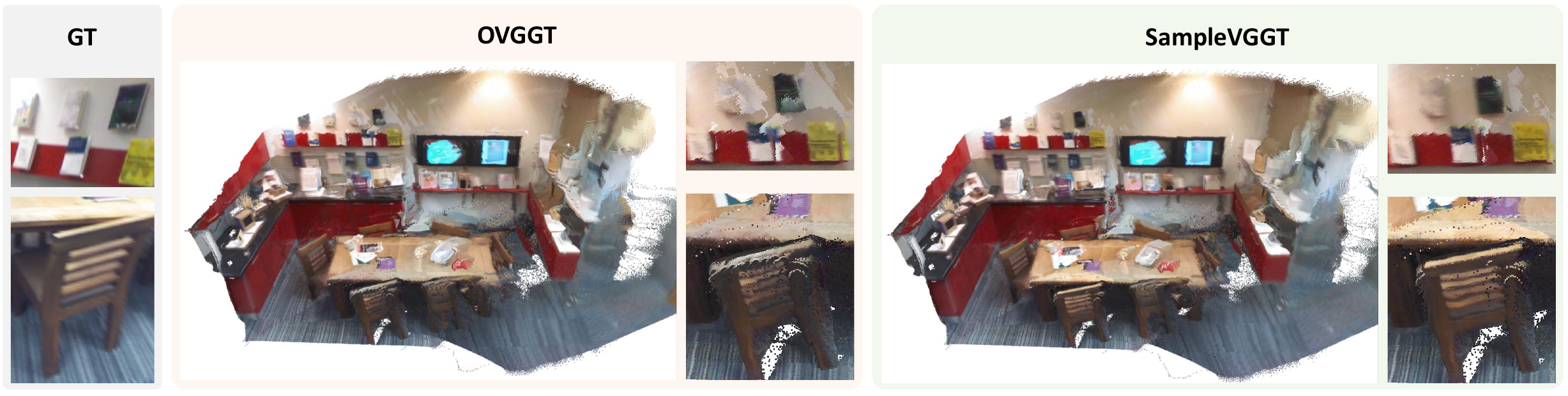}
    \caption{Qualitative comparison on scene reconstruction.}
    \label{fig:qualitative}
\end{figure*}

\paragraph{Baselines.}
The most closely related methods are InfiniteVGGT \cite{InfiniteVGGT}, IncVGGT \cite{incvggt}, and OVGGT \cite{OVGGT}, which build upon the causal architecture of StreamVGGT \cite{StreamVGGT} and employ KV cache eviction to maintain a fixed memory budget. We include StreamVGGT as a full-cache reference.
We also compare against RetrieveVGGT \cite{RetrieveVGGT}, which dynamically retrieves relevant historical frames from stored observations.
For broader comparison, we additionally evaluate against the other streaming 3D reconstruction architectures, including Spann3R \cite{Spann3R}, CUT3R \cite{CUT3R}, and Point3R \cite{Point3R}.

\paragraph{Implementation Details.}
Unless otherwise specified, we use a default cache budget of 24 frames, corresponding to approximately 600K tokens across all layers, and conduct experiments on a single NVIDIA RTX 6000 Ada GPU with 48 GB of memory. 
This fixed budget enables long inference with bounded memory consumption.
For PAR, we randomly sample 10\% of the predicted 3D points and set the geometric overlap threshold to 0.2.
We allocate a maximum of three anchor frames, with a minimum interval of 100 frames between consecutive anchor registrations.

\subsection{3D Reconstruction}
\label{4_1}

We evaluate reconstruction performance on the 7-Scenes \cite{7scenes} and NRGBD \cite{NRGBD} datasets, following prior works \cite{TTT3R, InfiniteVGGT, OVGGT}, and report Accuracy (Acc), Completeness (Comp), and Normal Consistency (NC). 

As shown in Tab.~\ref{tab:mv_recon}, VGGT-based architectures generally achieve superior reconstruction accuracy compared to other streaming baselines, demonstrating the effectiveness of their geometric representations. 
However, StreamVGGT rapidly exhausts GPU memory and fails to process long sequences, whereas SampleVGGT achieves state-of-the-art reconstruction performance under a fixed memory budget. 
Specifically, \textbf{SampleVGGT reduces mean Acc error by 21\% on 7-Scenes and 38\% on NRGBD} compared to OVGGT, the strongest existing baseline, in terms of reconstruction accuracy. SampleVGGT also achieves the highest NC on both datasets, while maintaining competitive completeness. 
Notably, SampleVGGT outperforms RetrieveVGGT in reconstruction accuracy despite permanently evicting tokens, \textbf{whereas RetrieveVGGT retains full KV representations of stored historical frames} for retrieval. 
These results highlight the effectiveness of balanced, score-independent eviction in preserving diverse geometric information, suggesting that selective retention based on importance scores does not necessarily provide the most effective context for dense 3D reconstruction.

Qualitative comparisons in Fig.~\ref{fig:qualitative} further demonstrate the effectiveness of SampleVGGT over long sequences.
We compare visually against OVGGT, the strongest competing eviction-based method.
While both methods recover the overall scene structure, SampleVGGT produces sharper and more coherent geometric details (such as wall-mounted objects, as well as the chair at the front) whereas OVGGT exhibits more noticeable blurring and geometric artifacts.

\subsection{Video Depth Estimation}
\label{4_2}

Following prior works \cite{StreamVGGT, InfiniteVGGT, OVGGT}, we evaluate SampleVGGT on long-sequence video depth estimation using two widely adopted datasets: Bonn \cite{bonn} and Sintel \cite{sintel}. We report two standard metrics: Absolute Relative Error (Abs Rel) and the percentage of depth predictions within a factor of 1.25 of the ground truth ($\delta_{1.25}$).

As shown in Tab.~\ref{tab:video_depth}, SampleVGGT consistently achieves the best and second-best performance across all datasets and evaluation metrics, with OVGGT and RetrieveVGGT being the strongest baselines. 
Particularly, SampleVGGT reduces Abs Rel on Bonn from 0.080 to 0.074, representing an \textbf{8\% improvement over the second-best method.} These results further demonstrate that our balanced sampling strategy effectively preserves geometric information for accurate depth estimation over long sequences.

\subsection{Camera Pose Estimation}
\label{4_3}

\begin{table}[t]
\centering
\caption{Camera pose estimation performance on TUM and ScanNet. The \best{best} and \sbest{second-best} results are highlighted per dataset.}
\label{tab:pose_results}
\resizebox{\columnwidth}{!}{
\begin{tabular}{l c ccc}
\toprule
Method & Dataset & ATE $\downarrow$ & RPE trans $\downarrow$ & RPE rot $\downarrow$ \\
\midrule
InfiniteVGGT \cite{InfiniteVGGT} & \multirow{4}{*}{TUM} & 0.07824 & 0.01795 & 0.43460 \\
IncVGGT \cite{incvggt} & & 0.07170 & \best{0.00994} & \sbest{0.32325} \\
OVGGT \cite{OVGGT} & & \sbest{0.05828} & 0.01723 & 0.41388 \\
\textbf{SampleVGGT} & & \best{0.04991} & \sbest{0.01069} & \best{0.30230} \\
\midrule
InfiniteVGGT \cite{InfiniteVGGT} & \multirow{4}{*}{ScanNet} & 0.71453 & 0.10858 & 7.35977 \\
IncVGGT \cite{incvggt} & & 0.50368 & \sbest{0.10213} & \sbest{5.76773} \\
OVGGT \cite{OVGGT} & & \sbest{0.39598} & 0.13644 & 7.11540 \\
\textbf{SampleVGGT} & & \best{0.30044} & \best{0.09784} & \best{4.25976} \\
\bottomrule
\end{tabular}
}
\end{table}

We evaluate camera pose estimation on the TUM \cite{TUM} and ScanNet \cite{scannet} datasets using Absolute Trajectory Error (ATE), Relative Pose Error in translation (RPE trans), and rotation (RPE rot). 
Notably, our \textbf{ScanNet evaluation includes ultra-long sequences of up to approximately 8,500 frames,} providing a challenging benchmark for long-term pose estimation.

As shown in Tab.~\ref{tab:pose_results}, SampleVGGT achieves strong performance on both datasets. SampleVGGT achieves the best ATE and RPE rotation on TUM, while closely matching the best RPE translation, and outperforms all baselines across all metrics on ScanNet. Compared to OVGGT, our method reduces ATE, RPE translation, and RPE rotation by \textbf{14\%, 38\%, and 27\% on TUM}, and \textbf{24\%, 28\%, and 40\% on ScanNet}, respectively.

\begin{figure}[t]
    \centering
    \includegraphics[width=\linewidth]{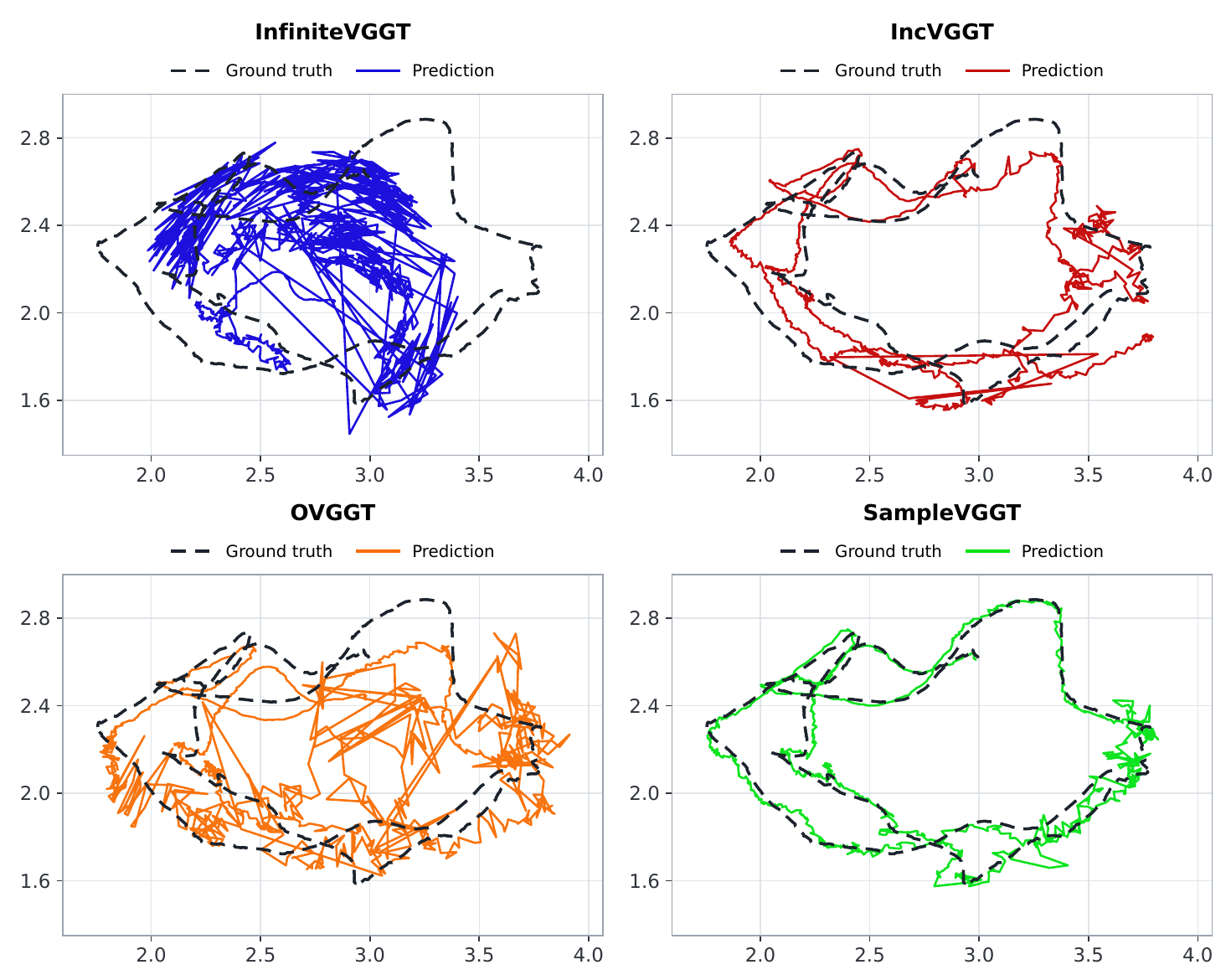} 
    \caption{Qualitative comparison on pose estimation.}
    \label{fig:pose_quanlitative}
\end{figure}

The qualitative comparisons in Fig.~\ref{fig:pose_quanlitative} further support these findings. 
SampleVGGT closely follows the ground-truth trajectory, exhibiting substantially less deviation than IncVGGT and OVGGT, while InfiniteVGGT suffers from severe trajectory drift and fails to track the camera motion. These observations further highlight the ability of SampleVGGT to maintain long-term geometric consistency.
\subsection{Efficiency Analysis}
\label{4_5}

\begin{figure*}[t]
    \centering
    \includegraphics[width=\linewidth]{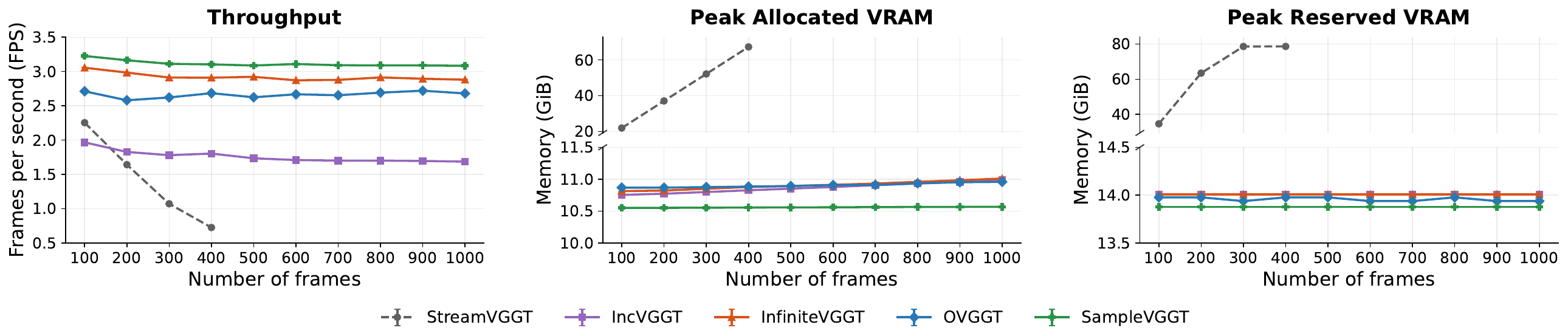}
    \caption{\textbf{Efficiency comparison.} Throughput, peak allocated VRAM, and peak reserved VRAM as sequence length increases.}
    \label{fig:efficiency}
\end{figure*}

To evaluate inference efficiency, we measure throughput and GPU memory consumption on a single NVIDIA A100 80GB GPU, following the same experimental settings as the 7-Scenes evaluation in Sec.~\ref{4_1}.

SampleVGGT consistently achieves the highest throughput across all sequence lengths. Notably, at shorter sequences, methods relying on attention scores exhibit even lower throughput than the full-cache baseline due to their incompatibility with FlashAttention. As sequence length increases, StreamVGGT's throughput declines due to its growing KV cache, whereas eviction-based methods maintain relatively stable throughput through bounded memory.

Regarding memory efficiency, StreamVGGT exhibits rapidly increasing VRAM consumption and ends up with OOM, while eviction-based methods maintain bounded memory usage. Among these methods, SampleVGGT achieves the lowest peak allocated and reserved VRAM.

These efficiency gains stem from eliminating importance scoring and ranking, alongside prospective anchor registration and uniform cache allocation that avoid retroactive KV cache updates. Overall, these results demonstrate SampleVGGT's advantages in maintaining high throughput and low memory consumption over long sequences.

\section{Ablation Study}
\label{ablation}

\subsection{Balanced and Unbiased Token Selection}

\begin{table}[t]
\centering
\caption{Performance comparison of sampling methods grouped by frame budget. The \best{best} results are highlighted per budget.}
\label{tab:sampling_budgets}
\resizebox{\columnwidth}{!}{
\begin{tabular}{l c cccccc}
\toprule
\multirow{2}{*}{Method} & \multirow{2}{*}{\begin{tabular}{@{}c@{}}Budget\\(frames)\end{tabular}} & \multicolumn{2}{c}{Acc $\downarrow$} & \multicolumn{2}{c}{Comp $\downarrow$} & \multicolumn{2}{c}{NC $\uparrow$} \\
\cmidrule(lr){3-4} \cmidrule(lr){5-6} \cmidrule(lr){7-8}
& & Mean & Med. & Mean & Med. & Mean & Med. \\
\midrule
Random & 24 & 0.103 & 0.039 & 0.048 & 0.006 & 0.552 & 0.577 \\
Stride & 24 & 0.053 & 0.022 & 0.041 & 0.005 & 0.556 & 0.585 \\
SampleVGGT & 24 & \best{0.019} & \best{0.006} & \best{0.020} & \best{0.004} & \best{0.564} & \best{0.596} \\
\midrule
Random & 12 & 0.118 & 0.037 & 0.051 & 0.006 & 0.553 & 0.579 \\
Stride & 12 & 0.066 & 0.034 & 0.053 & 0.006 & 0.556 & 0.583 \\
SampleVGGT & 12 & \best{0.025} & \best{0.008} & \best{0.028} & \best{0.005} & \best{0.564} & \best{0.598} \\
\bottomrule
\end{tabular}
}
\end{table}

To evaluate the effectiveness of our proposed balanced and unbiased eviction strategy, we compare it against two score-independent alternatives: random eviction and stride-based eviction.
All methods use identical experimental settings, differing only in the way tokens are evicted.
Random eviction provides unbiased token selection with uniform random sampling, while stride-based sampling retains regularly spaced tokens to ensure balanced spatial coverage.

As shown in Tab.~\ref{tab:sampling_budgets}, SampleVGGT substantially outperforms both alternatives across all metrics under 12- and 24-frame budgets, reducing mean Acc error by over 60\% compared to stride-based eviction and approximately 80\% compared to random eviction. 
Despite its unbiased selection, random eviction suffers from temporal imbalance due to repeated eviction of historical tokens, while stride-based sampling introduces spatial selection bias by repeatedly retaining tokens at fixed positions.
In contrast, SampleVGGT combines temporally balanced retention with unbiased random sampling, maintaining historical representation while avoiding systematic spatial preferences. These results highlight the importance of combining temporal balance with unbiased spatial selection for accurate geometric reconstruction.
\subsection{Sampling Stability}
\label{sec:sampling_stability}

\begin{table}[t]
\centering
\caption{Performance on pumpkin-01 sequence \cite{7scenes} with 10 different seeds. Results are reported as mean $\pm$ standard deviation.}
\label{tab:sampling_stability}
\resizebox{\columnwidth}{!}{
\begin{tabular}{l c ccc}
\toprule
Method  & Acc $\downarrow$ & Comp $\downarrow$ & NC $\uparrow$ \\
\midrule
IncVGGT  & 0.048 $\pm$ 0.000 & 0.024 $\pm$ 0.000 & 0.566 $\pm$ 0.000 \\
SampleVGGT  & 0.038 $\pm$ 0.002 & 0.019 $\pm$ 0.001 & 0.575 $\pm$ 0.002 \\
\bottomrule
\end{tabular}
}
\end{table}

To further evaluate the robustness of SampleVGGT, we conduct 10 independent runs on the same long sequence (pumpkin-01 from 7-Scenes) using different random seeds while keeping all other configurations fixed. We report the mean and standard deviation of Accuracy (Acc), Completeness (Comp), and Normal Consistency (NC).

As shown in Tab.~\ref{tab:sampling_stability}, SampleVGGT consistently outperforms the attention-based IncVGGT across all metrics while maintaining low standard deviations. Even with unfavorable variations, SampleVGGT still outperforms IncVGGT across all metrics. These results demonstrate that our balanced sampling strategy delivers stable reconstruction quality without relying on favorable random selections.


\subsection{Extension to Other 3D Models}

\begin{table}[t]
\centering
\caption{Performance comparison with Lingbot-Map backbone across different frame budgets. The \best{best} results are highlighted.}
\label{tab:lingbot_comparison}
\resizebox{\columnwidth}{!}{
\begin{tabular}{l c cccc}
\toprule
\multirow{2}{*}{Method} & \multirow{2}{*}{\begin{tabular}{@{}c@{}}Budget\\(frames)\end{tabular}} & \multicolumn{4}{c}{Metrics} \\
\cmidrule(lr){3-6}
& & ATE $\downarrow$ & Acc $\downarrow$ & Comp $\downarrow$ & NC $\uparrow$ \\
\midrule
GCA \cite{lingbot} & 24 & 0.075 & 0.026 & \best{0.018} & 0.555 \\
SampleVGGT & 24 & \best{0.071} & \best{0.019} & \best{0.018} & \best{0.557} \\
\midrule
GCA \cite{lingbot} & 12 & 0.117 & 0.047 & 0.026 & 0.556 \\
SampleVGGT & 12 & \best{0.074} & \best{0.021} & \best{0.017} & \best{0.557} \\
\bottomrule
\end{tabular}
}
\end{table}

Beyond VGGT-based architectures, other streaming 3D models also employ KV caching to preserve historical geometric information. Among them, LingBot-Map \cite{lingbot} introduces a Geometric Context Transformer (GCT) with Geometric Context Attention (GCA), which organizes historical information into anchor context, local pose-reference windows, and compact trajectory memory. Unlike training-free eviction methods, \textbf{GCA is integrated into the architecture and jointly optimized during model training.}

To demonstrate the generalizability of SampleVGGT, we integrate our sampling-based eviction strategy into the LingBot-Map and evaluate its performance on the 7-Scenes dataset under different frame budgets. As shown in Tab.~\ref{tab:lingbot_comparison}, SampleVGGT consistently matches or outperforms the original GCA across all metrics and frame budgets. Notably, with a 12-frame budget, \textbf{SampleVGGT reduces ATE by 37\%, reconstruction Acc error by 55\%, and Comp error by 35\% compared to GCA.} Even with a larger 24-frame budget, SampleVGGT achieves a 27\% improvement in Acc. These results show that our lightweight, training-free eviction strategy generalizes well to other geometric architectures, outperforming even mechanisms specifically designed and trained for their respective models.
\section{Conclusion}
\label{conclusion}


We present SampleVGGT, a training-free framework that is among \textbf{the first to depart from the conventional reliance on importance-based KV cache eviction} for efficient long-horizon 3D geometry streaming.
We identify selection bias and computational overhead as key limitations of existing methods. Instead, SampleVGGT combines unbiased sampling with temporally balanced retention to preserve diverse geometric information without expensive importance scoring or ranking.
Furthermore, Prospective Anchor Registration exploits temporal continuity to eliminate the retroactive KV cache updates while preserving complete and complementary geometric references.
Extensive evaluations across 3D reconstruction, depth and camera pose estimation demonstrate state-of-the-art accuracy and efficiency, including on ultra-long sequences. 
Beyond VGGT, we demonstrate that the underlying principle can be adapted to other geometric architectures without additional training.
Overall, \textbf{our findings challenge importance-based approaches and establish balanced and unbiased sampling as a promising alternative direction} to KV cache eviction for efficient long-horizon geometric inference.

\section*{LLM Usage Statement}
OpenAI's ChatGPT was used solely for writing refinement and code debugging. They were not involved in any novel methodological design, scientific contributions, or other essential research components.

{
    \small
    \bibliographystyle{ieeenat_fullname}
    \bibliography{main}
}

\clearpage
\setcounter{page}{1}
\maketitlesupplementary

\section{Analysis of Eviction Bias}

\begin{table}[t]
\centering
\caption{Controlled comparison of token selection strategies on 7-Scenes dataset. The \best{best} result is highlighted.}
\label{tab:suppl_bias}
\begin{tabular}{l c ccc}
\toprule
Method  & Acc $\downarrow$ & Comp $\downarrow$ & NC $\uparrow$ \\
\midrule
InfiniteVGGT & 0.0411        & 0.0210        & 0.6211 \\
IncVGGT      & 0.0241        & 0.0191        & 0.6235 \\
OVGGT        & 0.0292        & 0.0202        & 0.6230 \\
SampleVGGT   & \best{0.0201} & \best{0.0189} & \best{0.6246} \\
\bottomrule
\end{tabular}
\end{table}

\begin{figure*}[t]
    \centering

    \begin{subfigure}[b]{0.245\textwidth}
        \centering
        \includegraphics[width=\linewidth]{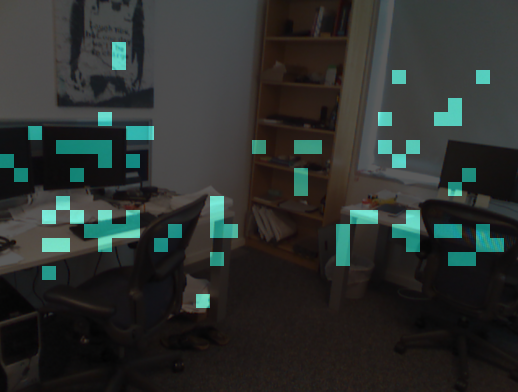}
        \caption{InfiniteVGGT at frame 1}
    \end{subfigure}
    \hfill
    \begin{subfigure}[b]{0.245\textwidth}
        \centering
        \includegraphics[width=\linewidth]{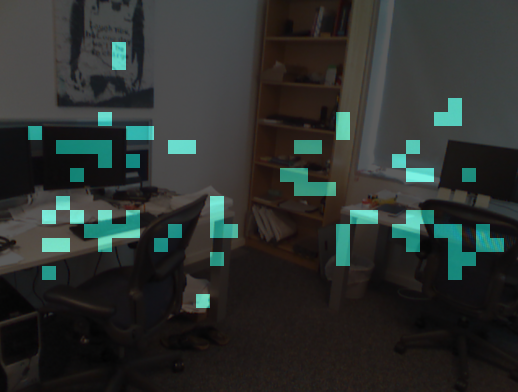}
        \caption{IncVGGT at frame 1}
    \end{subfigure}
    \hfill
    \begin{subfigure}[b]{0.245\textwidth}
        \centering
        \includegraphics[width=\linewidth]{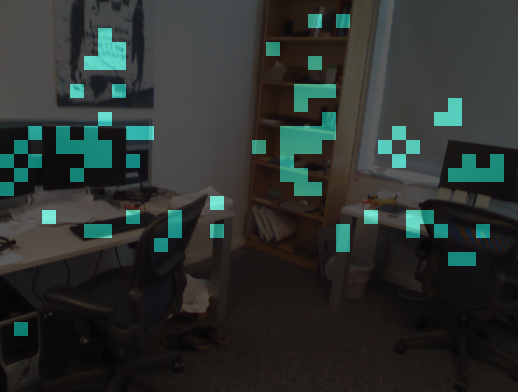}
        \caption{OVGGT at frame 1}
    \end{subfigure}
    \begin{subfigure}[b]{0.245\textwidth}
        \centering
        \includegraphics[width=\linewidth]{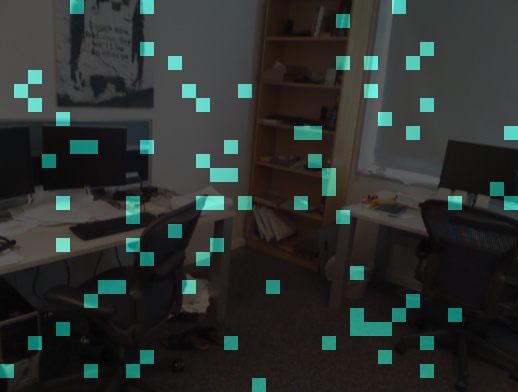}
        \caption{SampleVGGT at frame 1}
    \end{subfigure}


    \begin{subfigure}[b]{0.245\textwidth}
        \centering
        \includegraphics[width=\linewidth]{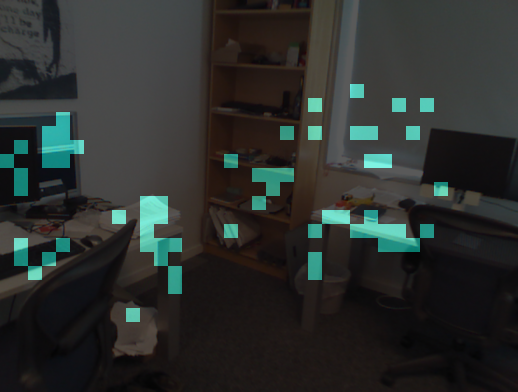}
        \caption{InfiniteVGGT at frame 14}
    \end{subfigure}
    \hfill
    \begin{subfigure}[b]{0.245\textwidth}
        \centering
        \includegraphics[width=\linewidth]{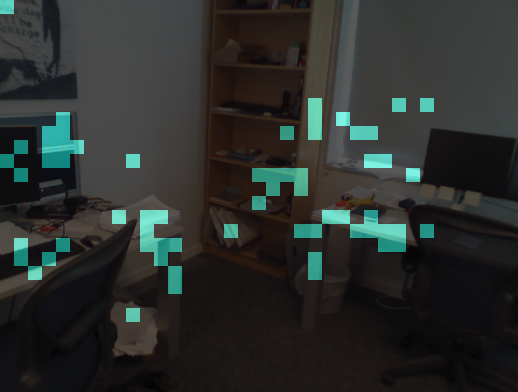}
        \caption{IncVGGT at frame 14}
    \end{subfigure}
    \hfill
    \begin{subfigure}[b]{0.245\textwidth}
        \centering
        \includegraphics[width=\linewidth]{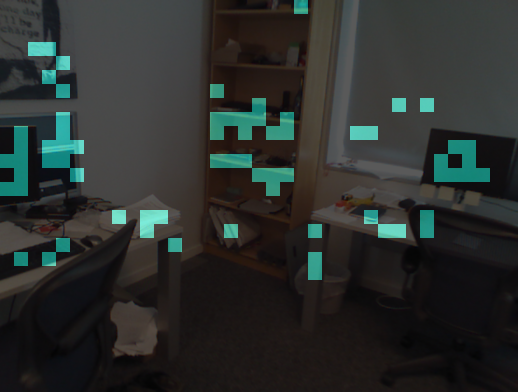}
        \caption{OVGGT at frame 14}
    \end{subfigure}
    \begin{subfigure}[b]{0.245\textwidth}
        \centering
        \includegraphics[width=\linewidth]{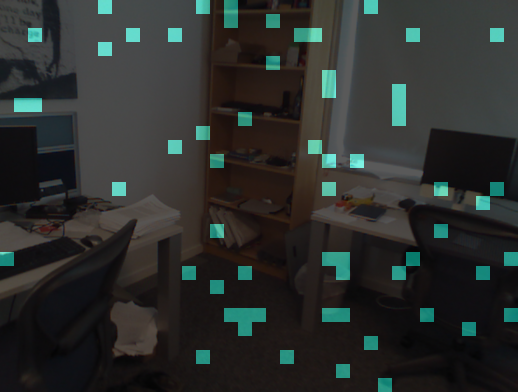}
        \caption{SampleVGGT at frame 14}
    \end{subfigure}

    \caption{\textbf{Visualization of Token Selection Bias.} Comparison of retained tokens across different methods on the office/seq-07 sequence from 7-Scenes. Retained tokens are highlighted, with visualizations taken from Layer 3, Head 1.}
    \label{fig:suppl_bias}    
\end{figure*}

To isolate the impact of token selection from other cache management mechanisms, we conduct a controlled experiment by disabling anchor protection and adaptive budget allocation for all methods.
Specifically, we process 15 frames without eviction, then perform a single eviction operation to reduce the historical KV cache to the equivalent token count of one frame.
The subsequent global attention computation uses only the retained historical KV representations, with no further eviction, eliminating the temporal imbalance caused by repeated eviction and enabling a \textbf{direct comparison of token selection strategies} under identical cache budgets.

\subsection{3D Reconstruction Quality Comparison}
As shown in Tab.~\ref{tab:suppl_bias}, our score-independent sampling strategy outperforms all importance-based methods across all reconstruction metrics.
Compared to IncVGGT, the strongest competing method in this experiment, our approach reduces reconstruction accuracy (Acc) error by 17\%, while also achieving better completeness (Comp) and normal consistency (NC).
Since all other cache management mechanisms are excluded, these results highlight the effectiveness of unbiased token selection in preserving useful geometric information.

\subsection{Visualization of Selection Bias}

\begin{table}[tb]
\centering
\caption{Quantitative comparison of 3D spatial coverage
and cross-frame redundancy under different voxel resolutions, averaged across all layers and heads. The \best{best} results are highlighted.}
\label{tab:spatial_coverage}
\resizebox{\columnwidth}{!}{
\begin{tabular}{lcccc}
\toprule
\multirow{2}{*}{Method}
& \multicolumn{2}{c}{2 cm}
& \multicolumn{2}{c}{5 cm} \\
\cmidrule(lr){2-3} \cmidrule(lr){4-5}
& Coverage $\uparrow$
& Frames/Voxel $\downarrow$
& Coverage $\uparrow$
& Frames/Voxel $\downarrow$ \\
\midrule
IncVGGT      & 19.92\% & 1.80 & 31.95\% & 2.61 \\
InfiniteVGGT & 16.90\% & 1.90 & 26.52\% & 2.71 \\
OVGGT        & 20.02\% & 1.55 & 32.93\% & 2.08 \\
SampleVGGT   & \best{28.30\%} & \best{1.25} & \best{50.40\%} & \best{1.70} \\
\bottomrule
\end{tabular}
}
\end{table}

Fig.~\ref{fig:suppl_bias} visualizes the spatial distribution of retained tokens from different historical frames.
Despite using different importance-estimation mechanisms, existing methods consistently favor certain visual regions (e.g., the computers are retained most of the time) across frames, even as camera viewpoints change, resulting in uneven spatial coverage. 
In contrast, SampleVGGT distributes retained tokens more broadly across different visual regions, preserving a more diverse representation of the scene, including geometric information from regions that other methods tend to overlook.
This observation suggests that \textbf{selection bias is not limited to attention-based eviction} but can also persist in methods incorporating alternative importance scoring mechanisms.

This selection bias can arise because \textbf{tokens representing similar visual content often exhibit similar numerical values}, causing score-based methods to repeatedly favor certain visual regions by consistently ranking them highly.
Although methods such as InfiniteVGGT and OVGGT incorporate additional key-similarity information to adjust their importance scores, token selection remains fundamentally score-dependent.
These adjustments may reduce the degree of concentration in selected tokens, but certain visual regions can still be repeatedly prioritized over others, as the adjustments themselves depend on numerical key representations rather than explicitly handling spatial coverage.
Consequently, the underlying spatial selection bias may persist, as illustrated in Fig.~\ref{fig:suppl_bias}.

In contrast, our score-independent sampling avoids preferentially selecting tokens based on their feature values, providing a simple yet effective alternative for preserving geometric information.

\subsection{Quantitative Analysis of 3D Spatial Coverage}
To quantitatively investigate the spatial selection bias of importance-based eviction methods, we evaluate how much of the observed 3D scene is represented by retained tokens. 

We measure 3D spatial coverage by mapping each retained token to its corresponding $14 \times 14$ pixels and back-projecting valid pixels into a common world coordinate system using ground-truth depth, camera intrinsics, and poses.
We discretize the resulting 3D points into a shared voxel grid with voxel sizes of 2 cm and 5 cm. 
\textit{Coverage} is defined as the percentage of unique voxels represented by retained tokens relative to all voxels observed across the 15 input frames, counting each voxel only once regardless of repeated observations. Meanwhile, \textit{Frames/Voxel} measures the average number of distinct frames contributing retained pixels to each selected voxel.

As shown in Tab.~\ref{tab:spatial_coverage}, SampleVGGT consistently achieves higher coverage and fewer frames per voxel at both settings. Notably, at 5 cm resolution, \textbf{SampleVGGT improves spatial coverage by 53\% over OVGGT}, demonstrating that score-independent sampling preserves broader geometric coverage with less redundant selection across viewpoints.

\begin{figure*}[tb]
    \centering
    \includegraphics[width=\linewidth]{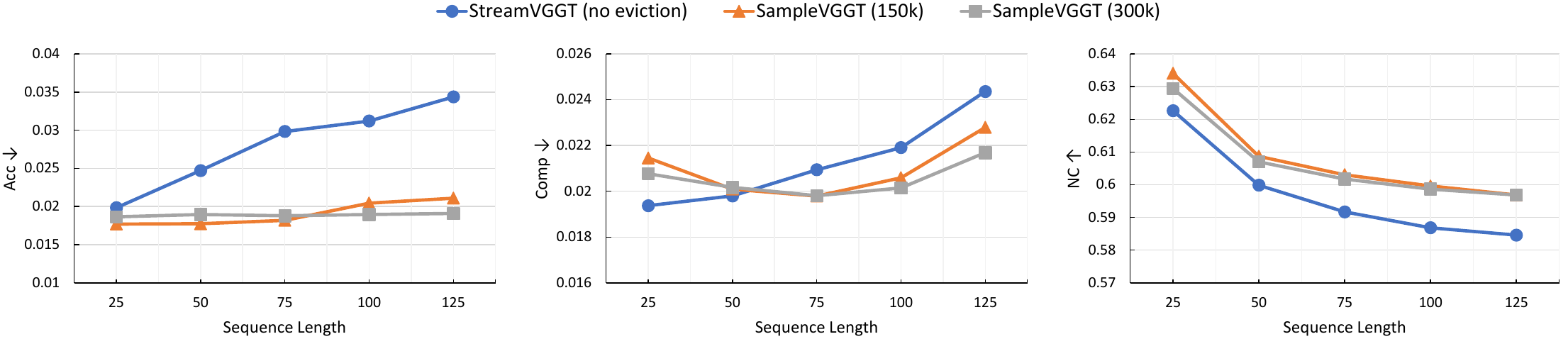}
    \caption{\textbf{Reconstruction quality vs. sequence length on 7-Scenes.} Mean Acc, Comp, and NC are plotted from 25 to 125 frames.}
    \label{fig:streamvggt}
\end{figure*}

\section{Comparison with Full-Cache StreamVGGT}
\label{sec:steramvggt_compare}
In the main paper, we evaluate on complete sequences, where StreamVGGT eventually encounters out-of-memory (OOM) errors due to its continuously growing KV cache.
To enable a direct comparison with this non-eviction baseline, we additionally evaluate both StreamVGGT and SampleVGGT on shorter sequences that fit within the available GPU memory.
This comparison allows us to assess the reconstruction quality of SampleVGGT under a bounded KV cache budget against StreamVGGT, which retains all historical tokens without eviction.

As shown in Fig. \ref{fig:streamvggt}, StreamVGGT exhibits progressively increasing reconstruction errors as the sequence length grows, alongside decreasing normal consistency. 
In contrast, SampleVGGT maintains substantially lower accuracy errors and higher normal consistency under both 150K and 300K token budgets (corresponding to 6 and 12 frames, respectively), while also achieving better completeness at longer sequence lengths. 
These results suggest that retaining all historical KV representations does not necessarily provide an accuracy upper bound, as accumulating redundant or noisy information may reduce the effectiveness of attention over geometrically informative tokens.

\section{Latency Breakdown}
\begin{figure}[t]
    \centering
    \includegraphics[width=\linewidth]{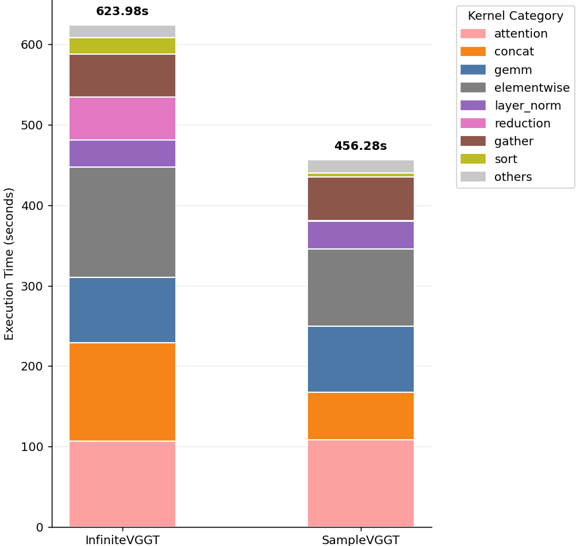} 
    \caption{InfiniteVGGT and SampleVGGT Latency Breakdown.}
    \label{fig:latency_breakdown}
\end{figure}

To further investigate the computational efficiency of SampleVGGT on resource-constrained devices, we conduct kernel-level profiling on an NVIDIA Jetson AGX Orin 32GB. As shown in Fig.~\ref{fig:latency_breakdown}, SampleVGGT reduces the total profiled GPU kernel execution time by 27\% compared to InfiniteVGGT. \textit{The improvement primarily comes from eliminating importance scoring and top-$k$ ranking, which reduces reduction, sorting, and element-wise overhead.}

SampleVGGT further reduces concatenation overhead by combining the retention indices of all tokens before gathering. Unlike InfiniteVGGT, which separately processes its different token types, our unified index-based selection avoids additional concatenation and memory movement.

\section{Additional Qualitative Results}
\label{sec:suppl_qualitative}

Due to the page limitations of the main paper, we provide additional qualitative comparisons for 3D reconstruction and camera pose estimation in this section.
These results further demonstrate that SampleVGGT achieves more accurate geometric reconstructions and camera trajectories than existing methods over long sequences.

\begin{figure*}[tb]
    \centering

    \noindent
    \makebox[0.25\textwidth][c]{\textbf{InfiniteVGGT}}%
    \makebox[0.25\textwidth][c]{\textbf{IncVGGT}}%
    \makebox[0.25\textwidth][c]{\textbf{OVGGT}}%
    \makebox[0.25\textwidth][c]{\textbf{SampleVGGT (Ours)}}%
    \par\vspace{0.1em}

    \includegraphics[width=\textwidth]{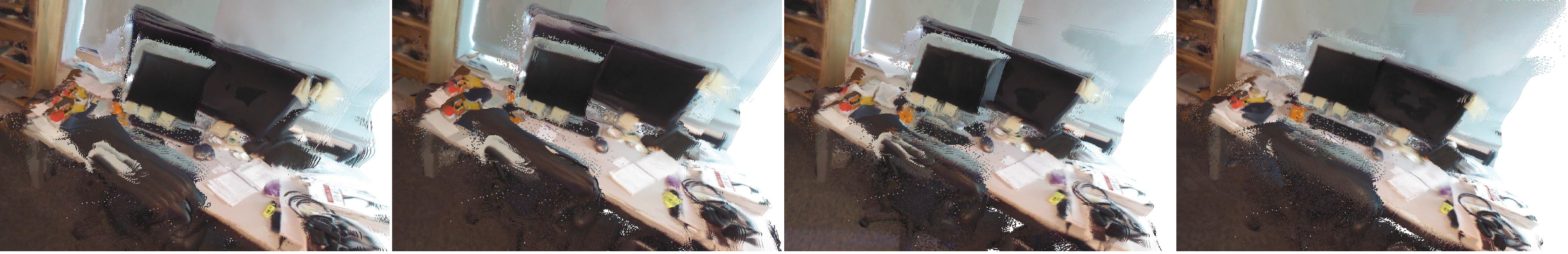}
    \vspace{0.01em}

    \includegraphics[width=\textwidth]{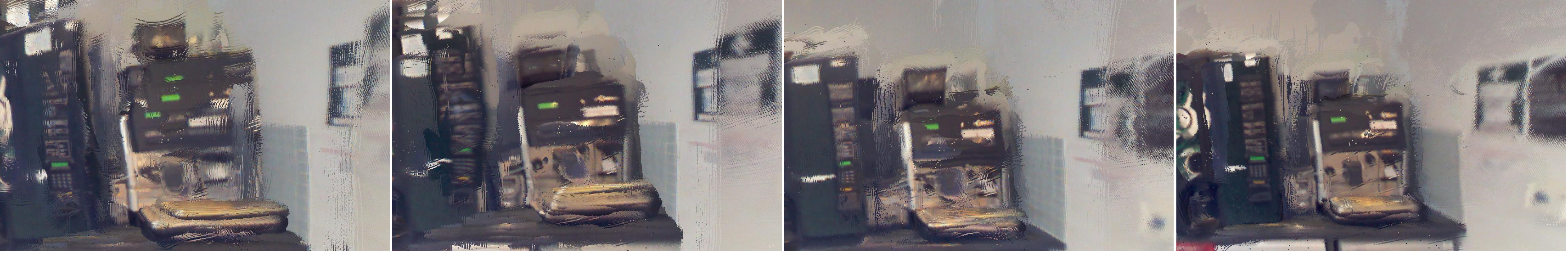}
    \vspace{0.01em}

    \includegraphics[width=\textwidth]{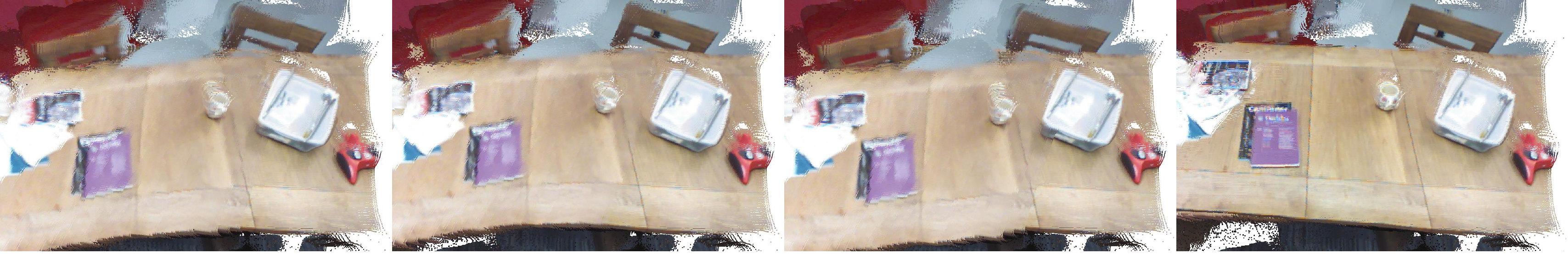}
    \vspace{0.01em}

    \includegraphics[width=\textwidth]{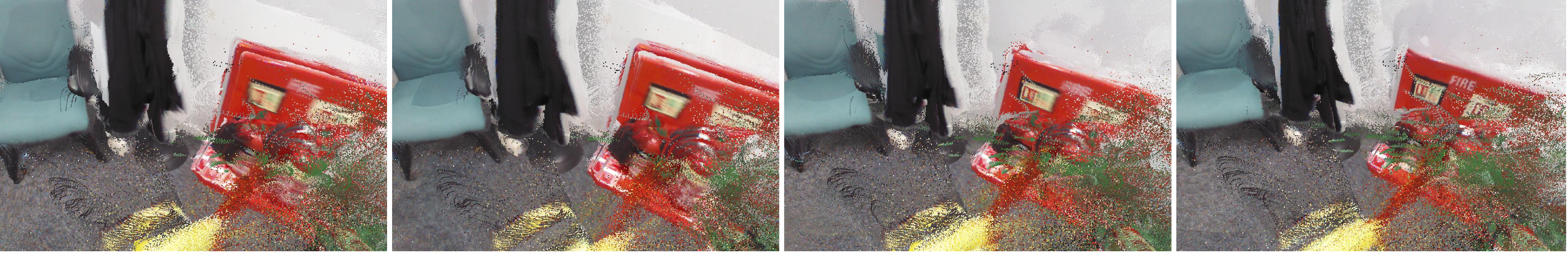}
    \vspace{0.01em}

    \includegraphics[width=\textwidth]{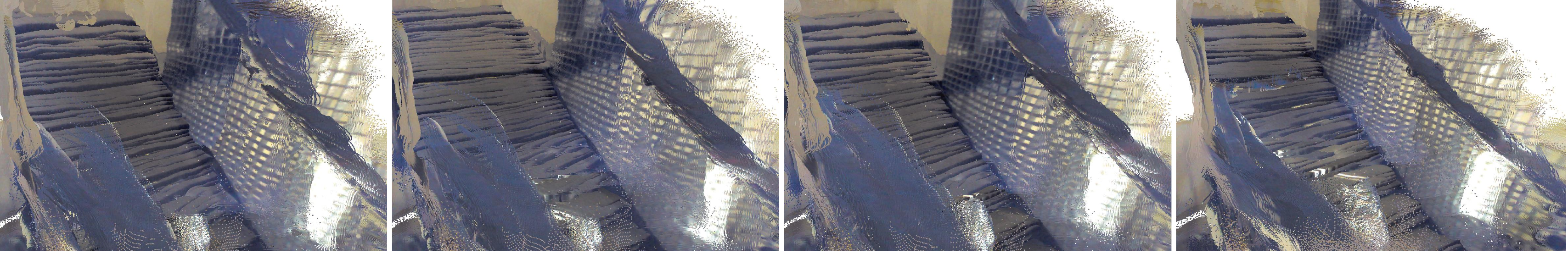}

    \caption{\textbf{3D Reconstruction Qualitative Results.} Comparisons across five sequences from the 7-Scenes dataset. Each row represents a different scene, with results arranged from left to right: InfiniteVGGT, IncVGGT, OVGGT, and SampleVGGT.}
    \label{fig:suppl_recon}
\end{figure*}

\textbf{3D Reconstruction.} As shown in Fig.~\ref{fig:suppl_recon}, SampleVGGT consistently produces sharper and more geometrically coherent reconstructions compared to existing methods. In particular, fine details such as the two monitors (first scene), the posters and the machine (second scene) are more clearly preserved, while the table (third scene) exhibits less geometric distortion. SampleVGGT also retains finer textual details, such as the word "Fire" on the red sign (fourth scene), and reconstructs the staircase (fifth scene) with more consistent geometry, whereas competing methods exhibit noticeable blurring and structural artifacts.

\begin{figure*}[tb]
    \centering

    \includegraphics[width=\textwidth]{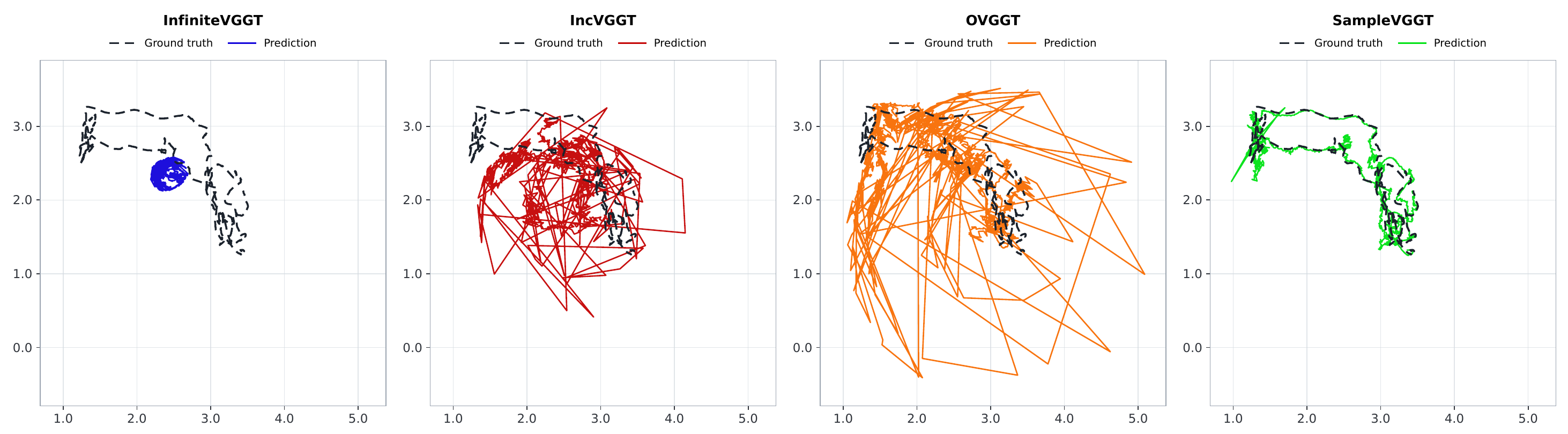}

    \includegraphics[width=\textwidth]{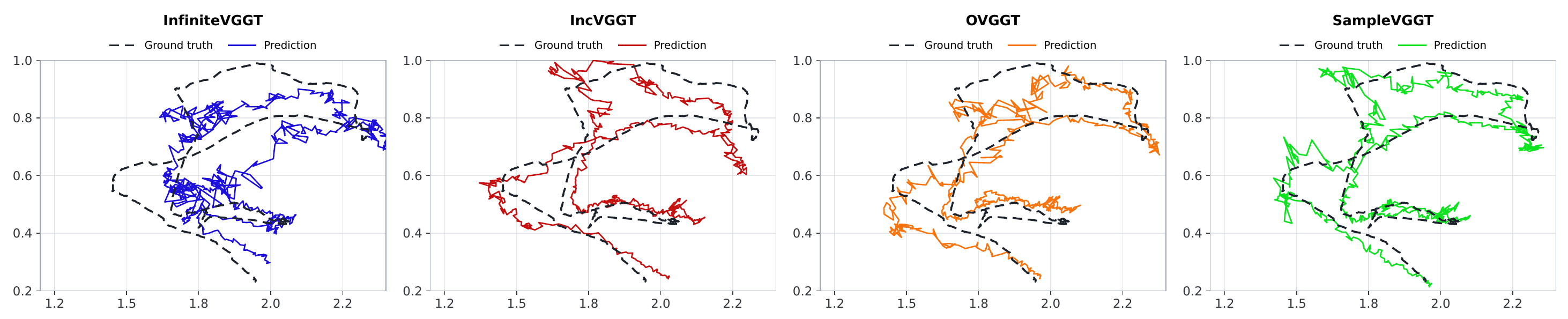}

    \includegraphics[width=\textwidth]{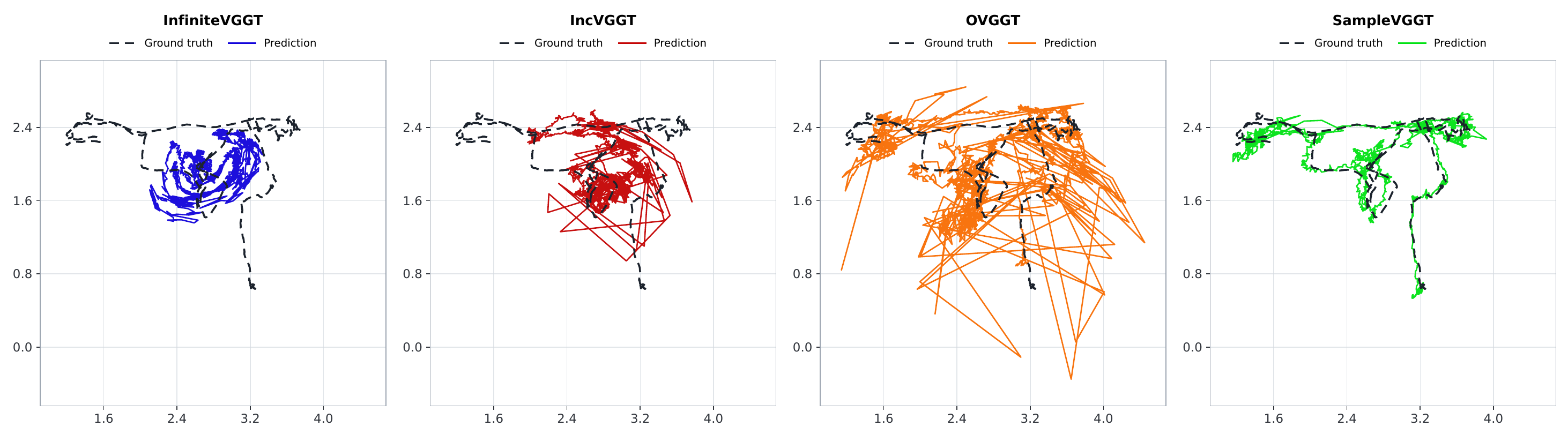}

    \includegraphics[width=\textwidth]{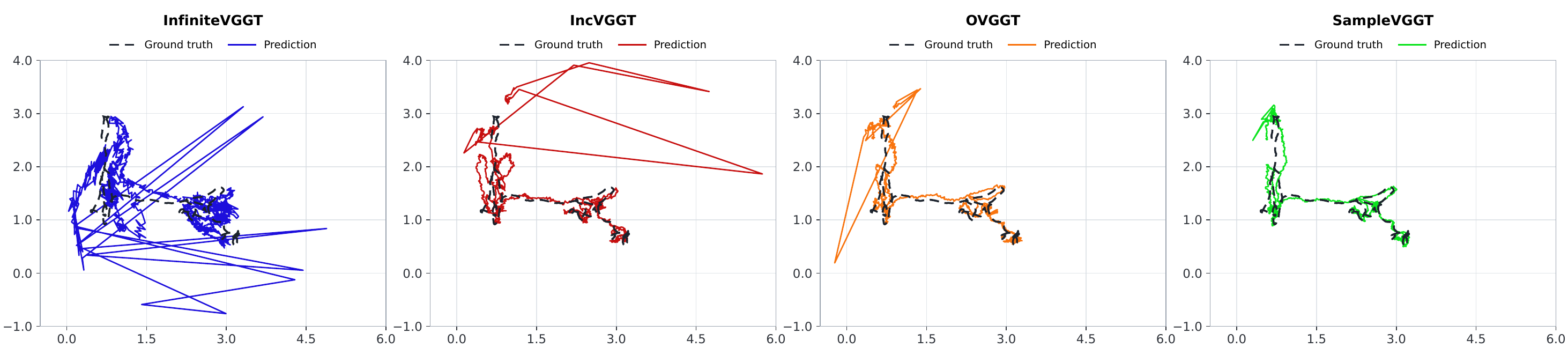}

    \includegraphics[width=\textwidth]{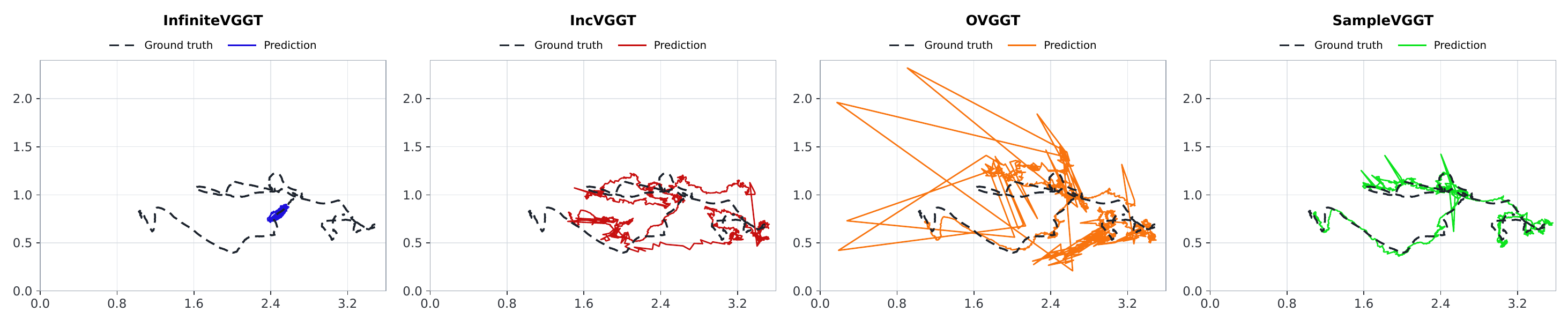}

    \caption{\textbf{Pose Estimation Qualitative Results.}
    Camera trajectory comparisons across five different sequences from the ScanNet dataset.}
    \label{fig:suppl_pose}
\end{figure*}

\textbf{Camera Pose Estimation.} As shown in Fig.~\ref{fig:suppl_pose}, SampleVGGT achieves more accurate camera pose estimation than the baselines across different sequences.
InfiniteVGGT frequently suffers from severe tracking failures, while IncVGGT and OVGGT exhibit substantial trajectory drift and often deviate significantly from the ground truth. 
In contrast, SampleVGGT produces trajectories that closely follow the ground truth. 

\section{Baseline Adaptation Implementation}
Following the prior work, we adopt the same baseline adaptations to enable fair evaluation while avoiding unnecessary GPU memory consumption. These modifications preserve the original model weights and inference logic, changing only the data loading and batching strategies.

\textbf{Spann3R.} Input frames are stored in CPU memory and transferred to the GPU on demand for sequential frame-pair processing.

\textbf{CUT3R.} We replace the original batch encoding with sequential frame-by-frame encoding and decoding to avoid excessive GPU memory consumption.

\textbf{Point3R.} We adopt chunked inference, encoding frames in batches of 10 followed by decoding, to balance memory efficiency and throughput.

\section{Effect of Anchor Frames}
In this section, we further investigate the effectiveness of our anchor protection scheme by evaluating different settings on the TUM dataset.
Note that demoted anchor frames enter the \textit{same eviction pool as regular historical frames and undergo the same sampling process.}

\subsection{Maximum Anchor Count}
We first vary the maximum number of protected anchor frames while keeping all other configurations unchanged.
As shown in Tab.~\ref{tab:anchor}, SampleVGGT exhibits the largest estimation errors without anchor frames, highlighting the importance of preserving complete geometric references.
With only one anchor frame, the improvement is limited, as a single reference may not provide sufficient geometric information across extended trajectories.
Increasing the number of anchors to three further improves performance across all metrics, while additional anchors provide negligible benefits, suggesting that a small number of well-selected anchors is sufficient to preserve reliable geometric references.

\begin{table}[t]
\centering
\caption{Effect of maximum anchor count on SampleVGGT camera pose estimation performance on TUM.}
\label{tab:anchor}
\begin{tabular}{c ccc}
\toprule
Max. Anchors & ATE $\downarrow$ & RPE trans $\downarrow$ & RPE rot $\downarrow$ \\
\midrule
0 & 0.05456 & 0.01141 & 0.31979 \\
1 & 0.05117 & 0.01098 & 0.30483 \\
3 & 0.04991 & 0.01069 & 0.30230 \\
5 & 0.05088 & 0.01085 & 0.30359 \\
\bottomrule
\end{tabular}
\end{table}

\subsection{Dynamic Anchor}
We further compare our dynamic registration with periodic selection at different fixed intervals, using the same maximum of three protected anchors.
As shown in Tab.~\ref{tab:anchor_dynamic}, dynamic anchor registration achieves the best performance across all metrics. Short intervals may preserve highly overlapping views, limiting the geometric diversity of protected anchors.
While longer intervals alleviate this issue, fixed-interval selection cannot adapt to changes in observed scene geometry, resulting in lower performance.
\begin{table}[t]
\centering
\caption{SampleVGGT camera pose estimation performance on TUM with different anchor selection strategies.}
\label{tab:anchor_dynamic}
\begin{tabular}{c ccc}
\toprule
Anchor type & ATE $\downarrow$ & RPE trans $\downarrow$ & RPE rot $\downarrow$ \\
\midrule
Dynamic      & 0.04991 & 0.01069 & 0.30230 \\
Periodic (50)  & 0.05328 & 0.01102 & 0.30968 \\
Periodic (100) & 0.05046 & 0.01104 & 0.30636 \\
Periodic (200) & 0.05048 & 0.01106 & 0.30478 \\
\bottomrule
\end{tabular}
\end{table}

\end{document}